\documentclass[10pt]{article}
\usepackage[arxiv]{tmlr}

\usepackage[T1]{fontenc}
\usepackage{amsmath,amssymb,mathtools}
\usepackage{graphicx}
\usepackage{booktabs}
\usepackage{multirow}
\usepackage{xcolor}
\usepackage{colortbl}
\usepackage{tikz}
\usepackage{microtype}
\usepackage[colorlinks=true,citecolor=tmlrblue,linkcolor=tmlrblue,urlcolor=tmlrblue]{hyperref}

\graphicspath{{figs/}}
\definecolor{tmlrblue}{RGB}{76,110,155}
\definecolor{clay}{HTML}{D97757}
\definecolor{catbg}{HTML}{EAF2FB}

\newcommand{\cat}{\textsc{cat}}
\newcommand{\ms}[2]{#1{\scriptsize$\pm$#2}}
\DeclareRobustCommand{\circled}[1]{\tikz[baseline=(c.base)]\node[circle,fill=black!72,text=white,inner sep=0.6pt,minimum size=1.15em,font=\tiny\bfseries](c){#1};}
\DeclareRobustCommand{\circledc}[1]{\tikz[baseline=(c.base)]\node[circle,fill=clay,text=white,inner sep=0.6pt,minimum size=1.15em,font=\tiny\bfseries](c){#1};}

\makeatletter
\def\cref@split#1:#2\@nil{#1}
\newcommand{\cref@name}[2]{%
  \edef\cref@p{\cref@split#2\@nil}%
  \def\cref@t{sec}\ifx\cref@p\cref@t #1{Section}{Section}\fi
  \def\cref@t{app}\ifx\cref@p\cref@t #1{Appendix}{Appendix}\fi
  \def\cref@t{fig}\ifx\cref@p\cref@t #1{Figure}{Figure}\fi
  \def\cref@t{tab}\ifx\cref@p\cref@t #1{Table}{Table}\fi
  \def\cref@t{eq}\ifx\cref@p\cref@t #1{Eq.}{Equation}\fi}
\DeclareRobustCommand{\cref}[1]{\cref@name{\@firstoftwo}{#1}~\ifx\cref@p\cref@eqp(\ref{#1})\else\ref{#1}\fi}
\DeclareRobustCommand{\Cref}[1]{\cref@name{\@secondoftwo}{#1}~\ifx\cref@p\cref@eqp(\ref{#1})\else\ref{#1}\fi}
\def\cref@eqp{eq}
\makeatother

\title{Control-Aware Tokenization \\ for Video World Models of Physical Interaction}

\author{%
  Haotian Xue, \; Lama Moukheiber, \; Yongxin Chen\\[6pt]
  Georgia Institute of Technology%
}

\projectlinks{%
  \begin{tabular}{@{} c @{\hskip 28pt} c @{}}
    \href{https://xavihart.github.io/CAT}{%
      \raisebox{-3pt}{\includegraphics[height=15pt]{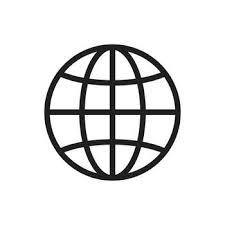}}%
      \hspace{5pt}\textsf{Project Page}%
    } &
    \href{https://github.com/xavihart/CAT}{%
      \raisebox{-3pt}{\includegraphics[height=14pt]{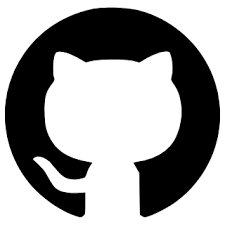}}%
      \hspace{5pt}\textsf{GitHub}%
    }
  \end{tabular}%
}

\begin{document}
\maketitle

\begin{figure}[h]
\vspace{-6pt}
\centering
\includegraphics[width=0.88\linewidth]{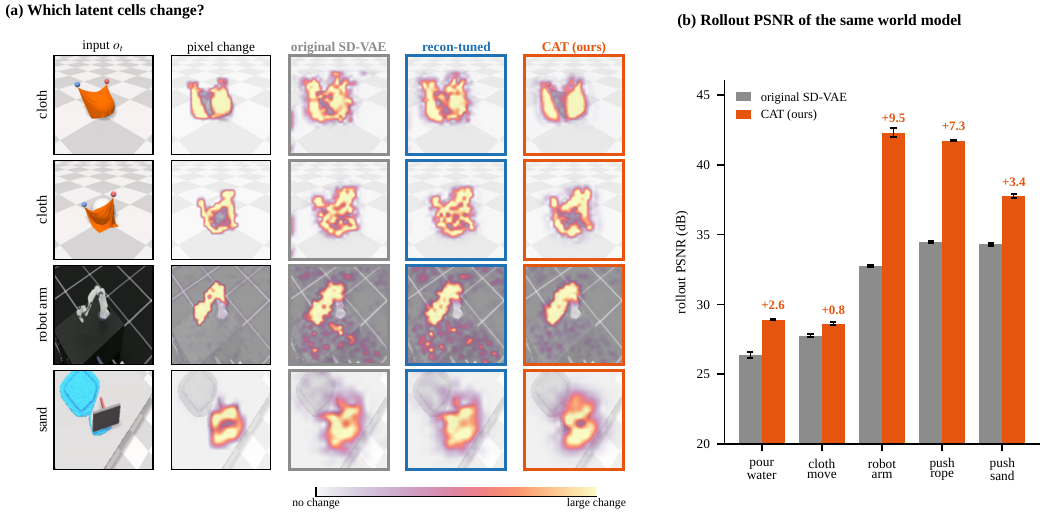}
\vspace{-4pt}
\caption{\textbf{Control-Aware Tokenization (\cat{}) adapts an image autoencoder to each subcategory of physical dynamics.} (a)~Four test frames showing the input, true four-step pixel motion, and latent change $|z_{t+4}-z_t|$ for each tokenizer (normalized per map; push sand median-subtracted at $2\times$ zoom). Stock SD-VAE and a reconstruction-tuned encoder (recon) respond strongly to static background patterns, whereas \cat{} concentrates latent change on the moving cloth, manipulator, and sand. (b)~Rollout PSNR of the identical 216M-parameter causal DiT world model on stock SD-VAE versus \cat{} latents. Domain adaptation drives most of the jump over frozen SD-VAE, and \cat{} adds up to $+1.30$\,dB over a budget-matched reconstruction-only control (\cref{tab:baselines}).}
\label{fig:teaser}
\end{figure}
\begin{abstract}
Latent video world models typically rely on a frozen image autoencoder pretrained solely for per-frame pixel reconstruction. Yet a latent space optimized to compress static appearance does not automatically make future states easy to forecast under control inputs. We introduce \textbf{Control-Aware Tokenization (\cat{})}, a dynamics-aware tokenizer adaptation recipe tailored to each subcategory of physical dynamics. Before training the world model, \cat{} fine-tunes the autoencoder with an action-conditioned latent prediction loss (backpropagating into the encoder through both input and target frames) alongside SIGReg regularization, then refits the decoder with the encoder frozen to restore sharpness. Under a controlled protocol that fixes the causal diffusion transformer, dataset, and compute budget, whitens every adapted latent space via channel-wise ZCA, and gives a reconstruction-only control matching decoder refinement, reconstruction fidelity and rollout predictability decouple across five ACWM-Phys regimes. Domain adaptation alone drives the largest jump over a frozen SD-VAE and is the necessary baseline. Over this budget-matched control, \cat{} consistently improves rollouts on articulated arm, deformable cloth, and rope pushing while matching it on passive fluid and granular scenes, despite reconstructing static frames less accurately. Finally, we show that predictive training aligns latent speed with visual motion and straightens latent trajectories, and we identify a temporal motion-collapse failure mode on rigid scenes with a simple diagnostic and mitigation.
\end{abstract}

% =============================================================================================
\section{Introduction}
\label{sec:intro}

Action-conditioned video world models forecast how a physical scene evolves under a sequence of control commands. To keep generative modeling tractable at high resolution, modern pipelines almost universally adopt a two-stage design: an image or video autoencoder (the \emph{tokenizer}) compresses every RGB frame into a compact latent grid, and a generative dynamics model such as a Diffusion Transformer (DiT) predicts future latents conditioned on past latents and actions \citep{rombach2022ldm,peebles2023dit,hafner2023dreamerv3,wu2024ivideogpt,nvidia2025cosmos}. In practice, the tokenizer is taken off the shelf, chosen for its static reconstruction quality, and left frozen throughout world-model training.

This division of labor hides a structural mismatch. A reconstruction-trained autoencoder has no incentive to distinguish controllable scene degrees of freedom from high-contrast static background textures. On the robot-arm environment of ACWM-Phys \citep{acwmphys2026}, for instance, a world model trained over stock SD-VAE latents frequently blurs or drops the thin, fast-moving manipulator (\cref{fig:rollouts}). Examining the encoder directly shows why: step-to-step changes in stock SD-VAE codes fire across the static floor grid nearly as strongly as over the moving arm itself (\cref{fig:teaser}a). Every bit of latent variance wasted on static background noise makes the downstream denoiser's prediction problem harder.

\begin{figure}[t]
\centering
\includegraphics[width=\linewidth]{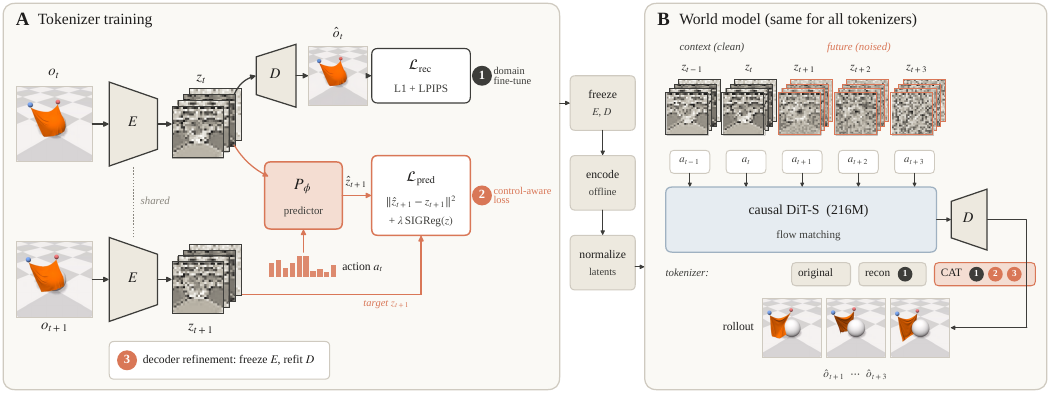}
\caption{\textbf{The \cat{} adaptation pipeline and controlled evaluation protocol}, illustrated on cloth manipulation. \textbf{(A)}~Tokenizer training. Consecutive frames $o_t, o_{t+1}$ pass through the shared SD-VAE encoder $E$ into 4-channel latents (stacked tiles). \circled{1}~Domain fine-tuning: $D$ reconstructs $o_t$ under $\mathcal{L}_{\rm rec}$ (where the \emph{recon} baseline stops). \circledc{2}~Control-aware loss (terracotta): a compact predictor $P_\phi$ maps $(z_t, a_t)$ to $\hat z_{t+1}$, and $\mathcal{L}_{\rm pred}$ pulls it toward $z_{t+1}$ with gradients backpropagating into $E$ through both branches (no stop-gradient), regularized by SIGReg; $P_\phi$ is discarded afterward. \circledc{3}~Decoder refinement: with $E$ frozen, $D$ is refit on $\mathcal{L}_{\rm rec}$ to restore visual fidelity while keeping latents identical. \textbf{(B)}~World model. After freezing the tokenizer, all frames are encoded offline and normalized via channel ZCA whitening. A causal DiT-S (216M) denoises future latents under independent per-frame noise levels given clean context and actions. World model, data, and compute budget are strictly identical across all tokenizers.}
\label{fig:pipeline}
\end{figure}

In this paper, we ask whether training a \emph{dynamics-aware tokenizer} tailored to each physical regime improves downstream generative world models, and when that supervision helps or fails. We propose \textbf{Control-Aware Tokenization (\cat{})}, which adapts a standard per-frame image VAE in three lightweight stages while leaving the downstream world-model architecture untouched (\cref{fig:pipeline}). First, we fine-tune the autoencoder jointly on pixel reconstruction and an action-conditioned latent prediction loss adapted from LeWorldModel \citep{lewm2026}: a small transformer predictor maps $(z_t, \bar a_t)$ to $\hat z_{t+1}$, and prediction gradients flow into the encoder through \emph{both} the input $z_t$ and the target $z_{t+1}$ (no stop-gradient), accompanied by SIGReg marginal regularization \citep{balestriero2025lejepa}. Because the predictor is deliberately low-capacity, the loss is minimized most easily when the encoder places action-driven motion along smooth, predictable latent directions. Second, because predictive supervision slightly dulls static image detail, we freeze the encoder and refit only the decoder on single-frame reconstruction, restoring visual fidelity without altering the latent space seen by the world model. Third, we normalize the fine-tuned latents back to the pretrained scale via channel-wise ZCA whitening.

A central theme of our study is that comparing tokenizers inside diffusion world models is easily confounded. Fine-tuning with a latent prediction loss can shrink latent norms by up to $10\times$ and induce severe channel anisotropy, directly interacting with the diffusion noise schedule. Meanwhile, extra decoder updates improve pixel metrics even if latent dynamics never improve. Without controlling for both factors, a new tokenizer objective can appear to outperform a baseline simply by landing on a luckier signal-to-noise scale or receiving more decoder gradient steps. We eliminate these confounds by holding the 216M-parameter causal DiT, training data, action alignment, and 60k-step budget strictly fixed, applying identical channel ZCA whitening to every adapted tokenizer, and giving a domain-adapted reconstruction baseline (\textbf{recon + dec.\ ref.}) the exact same decoder refinement phase.

This controlled study yields four findings that clarify how tokenizers govern world-model performance:
\begin{enumerate}
\item \textbf{Domain adaptation is the necessary baseline.} Simply fine-tuning SD-VAE on target-domain frames with its own reconstruction loss raises rollout PSNR across all five environments, including $+8.35$\,dB on robot arm and $+6.87$\,dB on push rope (\cref{tab:ladder}). Comparisons solely against a frozen generic VAE conflate domain adaptation with representation design.
\item \textbf{Reconstruction optimality does not imply prediction optimality.} Across every environment where static reconstruction was measured, the budget-matched control reconstructs held-out frames more accurately than \cat{} (\cref{fig:recroll}). Yet per-step rollout curves (\cref{fig:steps}) show a clean crossover: \cat{} trails at step~0 (re-encoding only) and overtakes the control from the very first predicted frame onward.
\item \textbf{Gains concentrate where actions directly drive visual change.} Measured against the budget-matched control with paired seeds, \cat{} improves rollout PSNR by $+1.30$\,dB on robot arm ($+1.61$\,dB on moving pixels, cutting arm pose error from $4.1$ to $3.4$), $+0.35$\,dB on cloth move, and $+0.25$\,dB on push rope (positive on every seed in all three environments), while matching the control on pour water ($+0.08$\,dB) and push sand ($+0.01$\,dB), where passive fluid or granular cascades dominate after action initiation (\cref{tab:main}, \cref{tab:baselines}). By contrast, VA-VAE-style semantic alignment to frozen DINOv2 features \citep{yao2025vavae} degrades rollouts below the reconstruction control on three of five environments.
\item \textbf{Unconstrained latent prediction admits temporal motion collapse.} On a sixth rigid pick-and-place environment (stack cube), removing stop-gradients allows the encoder to shrink frame-to-frame latent variance several-fold while keeping single-frame reconstructions sharp. We formalize a scale-free relative latent motion diagnostic $m(E)$ (\cref{sec:collapse}) that flags collapse cheaply after tokenizer training, and show how channel ZCA whitening and a simple motion floor mitigate its cost.
\end{enumerate}

% =============================================================================================
\section{Related Work}
\label{sec:related}

\paragraph{Latent video world models.}
Model-based reinforcement learning systems such as DreamerV3 and Dreamer 4 learn recurrent state-space dynamics inside compact latent spaces \citep{hafner2023dreamerv3,hafner2025dreamer4}. In interactive video generation, iVideoGPT \citep{wu2024ivideogpt} and Genie \citep{bruce2024genie} tokenize frames for autoregressive rollouts, while diffusion and flow-matching world models operate over frozen VAEs inherited from image or video synthesis \citep{rombach2022ldm,chen2024diffusionforcing,nvidia2025cosmos,wan2025}. Across these architectures, the tokenizer is either trained purely for reconstruction or reused without dynamics supervision. Rather than modifying the dynamics backbone, we isolate the tokenizer objective while holding the generative world model fixed.

\paragraph{Video tokenizers.}
Spatiotemporal tokenizers such as MAGVIT-v2 \citep{yu2024magvit2} and the Cosmos video tokenizers \citep{nvidia2025cosmos} compress space and time jointly under perceptual and adversarial reconstruction objectives. Although they improve visual fidelity and compression ratios, their losses do not incorporate control actions. Retaining a standard per-frame image VAE allows us to separate the effect of action-predictive supervision from architectural changes or temporal downsampling.

\paragraph{Temporal objectives for autoencoders.}
Several recent studies incorporate temporal structure directly into autoencoder training before fitting a dynamics model. GRWM regularizes latent geometry with a temporal contrastive objective to stabilize long-horizon world models \citep{xia2026grwm}, while PV-VAE trains a video VAE to reconstruct observed frames and decode dropped future frames from partial history \citep{zhao2026pvvae}. Inverse-dynamics probing across visual encoder families similarly indicates that action-relevant features emerge from temporal prediction rather than reconstruction quality \citep{yeom2026actionrelevant}. Closest to our setting, concurrent work by \citet{scardecchia2026predictable} adds temporal objectives with a past-conditioned decoder to make diffusion world-model latents easier to predict. \cat{} keeps the standard single-frame VAE architecture and decoder intact, performs action-conditioned prediction strictly in latent space with gradients reaching the encoder through both input and target, and controls rigorously for latent scale and decoder budget.

\paragraph{Representation alignment for diffusion.}
In image generation, REPA aligns hidden features of the \emph{denoiser} with a pretrained vision encoder while leaving the VAE fixed \citep{yu2024repa}, and 1-D tokenizers such as TiTok redesign token layout for compact reconstruction \citep{yu2024titok}. VA-VAE instead aligns the VAE latent grid itself with frozen DINOv2 patch features to smooth the diffusion landscape \citep{yao2025vavae}. We implement a budget-matched DINOv2 alignment baseline and show that single-frame semantic alignment behaves very differently from transition supervision in physical control domains (\cref{sec:dino}).

\paragraph{Action-predictive and JEPA representations.}
Forward and inverse dynamics losses have long been used to learn control-relevant state representations for robotics and offline RL \citep{islam2022acro,nair2022r3m,ma2023vip}, building on classical temporal coherence priors \citep{wiskott2002sfa,mobahi2009temporal}. Joint-embedding predictive architectures such as I-JEPA and V-JEPA likewise learn visual features by predicting masked latent targets \citep{assran2023ijepa,bardes2024vjepa}. Our stage-1 objective builds directly on LeWorldModel \citep{lewm2026}, which trains a pixel-to-latent JEPA world model end to end with SIGReg \citep{balestriero2025lejepa}. Whereas LeWorldModel omits pixel decoding and generative sampling altogether, we adapt its loss to a decodable VAE and evaluate its downstream impact on an independent flow-matching video world model.

% =============================================================================================
\section{Method}
\label{sec:method}

\subsection{Problem Setting and Action Alignment}
\label{sec:setting}

We consider trajectories $\{(o_t, a_t)\}_{t=1}^{T}$ of RGB observations $o_t \in \mathbb{R}^{3\times H\times W}$ and low-dimensional control actions $a_t \in \mathbb{R}^{d_a}$ driving each physical transition $o_t \to o_{t+1}$. Given an initial conditioning frame $o_t$ and a sequence of future actions $a_{t:t+K-1}$, an action-conditioned latent world model forecasts future frames $o_{t+1:t+K}$ via three components: an encoder $E$ maps each frame to a 4-channel spatial latent grid $z_t = E(o_t) \in \mathbb{R}^{4 \times \frac{H}{8} \times \frac{W}{8}}$, a generative dynamics model $G_\theta$ samples future latents $z_{t+1:t+K}$ conditioned on $z_t$ and actions, and a decoder $D$ projects predicted latents back to pixels for evaluation.

Action semantics differ across physical subcategories (\cref{tab:envs}):
\begin{itemize}
\item \emph{Incremental control:} \textbf{pour water} uses a 4-D vector (two active components incrementing cup position and tilt angle, accumulating to $\approx 2$\,rad over an episode, plus two identically zero channels); \textbf{cloth move} supplies 3-D per-step displacements and a constant grasp flag for each of two corner pickers (8-D); \textbf{robot arm} uses 7-D joint-space increments of an articulated 7-DoF manipulator.
\item \emph{Absolute target pose:} \textbf{push rope} specifies the pusher's 2-D planar position, while \textbf{push sand} specifies its fixed-height position and vertical-axis yaw (7-D). Because absolute commands specify the \emph{next} actuator configuration, the transition $o_t \to o_{t+1}$ is governed by $a_{t+1}$ rather than $a_t$. We apply this alignment consistently in both tokenizer adaptation and world-model training.
\end{itemize}
Because raw action coordinates span up to three orders of magnitude within a single environment (e.g., cloth displacements of $\sim 10^{-3}$ alongside unit grasp flags), we standardize every active action dimension to zero mean and unit variance using training-set statistics (\cref{app:impl}). Across all five environments, only $1.1\%$--$14\%$ of image pixels move over short horizons against largely static backgrounds. Holding $G_\theta$ fixed lets us study directly how $(E, D)$ should be adapted to each physical regime.

\subsection{Stage 1: Reconstruction vs.\ Control-Aware Adaptation}
\label{sec:cat}

All adapted tokenizers start from pretrained SD-VAE (ft-mse) \citep{rombach2022ldm} and fine-tune both $E$ and $D$ for 15k steps (batch size 24 frame pairs, AdamW).

\paragraph{Reconstruction-only adaptation (\textbf{recon}).}
Setting $w_p = \lambda = 0$ in \cref{eq:loss} fine-tunes SD-VAE purely on single-frame L1 and perceptual reconstruction \citep{zhang2018lpips}. This baseline adapts the encoder and decoder to domain geometry and textures without using transitions or actions.

\paragraph{Control-aware adaptation (\textbf{\cat{}}).}
\cat{} trains the same parameters from the same initialization for the same 15k steps on consecutive frame pairs $(o_t, o_{t+1})$ under
\begin{equation}
\mathcal{L} = \underbrace{\lVert D(z_t) - o_t \rVert_1 + \mathrm{LPIPS}\big(D(z_t), o_t\big)}_{\mathcal{L}_{\rm rec}}
\;+\; \underbrace{w_p \lVert P_\phi(z_t, \bar a_t) - z_{t+1} \rVert_2^2}_{\mathcal{L}_{\rm pred}}
\;+\; \lambda\,\mathrm{SIGReg}(z),
\label{eq:loss}
\end{equation}
where $z_t$ is the scaled posterior mean, $\bar a_t$ is the standardized action driving $o_t \to o_{t+1}$, and $P_\phi$ is a compact 6-layer AdaLN-conditioned transformer (width 384) discarded after tokenizer training. Following \citet{lewm2026}, we place \emph{no stop-gradient} on $z_{t+1}$, allowing $\mathcal{L}_{\rm pred}$ to shape $E$ through both the source and target latents. $\mathrm{SIGReg}(z)$ regularizes the flattened latent distribution toward an isotropic Gaussian via univariate Epps--Pulley characteristic-function tests along random 1-D projections \citep{epps1983test,balestriero2025lejepa}. We fix $w_p = 1$ and $\lambda = 0.1$ in all main experiments; \cref{app:ablations} confirms insensitivity across $\lambda \in [0.03, 1.0]$.

Keeping $P_\phi$ small is intentional: because a lightweight predictor cannot absorb erratic, high-frequency latent jumps on its own, reducing $\mathcal{L}_{\rm pred}$ pushes $E$ to organize action-driven motion along low-curvature, predictable latent directions, while $\mathcal{L}_{\rm rec}$ ensures static background appearance remains faithfully decodable.

\subsection{Stage 2: Frozen-Encoder Decoder Refinement}
\label{sec:dec}

Redirecting encoder capacity toward transition predictability trades away $0.3$--$1.0$\,dB of static frame reconstruction PSNR (\cref{fig:recroll}). To separate decoding blur from latent predictability, we freeze the encoder $E$ of the best stage-1 checkpoint and train only the decoder $D$ (and post-quantization convolution) for 12k additional steps under $\mathcal{L}_{\rm rec}$ alone. Because $E$ is frozen, the latent trajectories supplied to the world model are bit-for-bit identical before and after refinement; only pixel decoding changes. Crucially, we apply the exact same 12k-step decoder phase to \textbf{recon} to form our budget-matched control, \textbf{recon + dec.\ ref.} Unless stated otherwise, \cat{} denotes the full tokenizer with decoder refinement.

\subsection{Stage 3: Confound-Free Channel ZCA Normalization}
\label{sec:norm}

Fine-tuning alters raw latent statistics dramatically. As our encoder probes in \cref{app:probe} reveal, $\mathcal{L}_{\rm pred}$ shrinks overall latent norms by $1.6\times$ on pour water, $5.6\times$ on cloth move, and $10.2\times$ on robot arm, while reducing the participation ratio of the $4 \times 4$ channel covariance from $3.55$ down to $1.18$--$1.53$. Because flow-matching and diffusion noise schedules depend directly on signal-to-noise ratio, feeding unnormalized latents into $G_\theta$ confounds representation quality with noise-schedule mismatch.

We keep the stock SD-VAE at its released scaling factor. For \emph{every} fine-tuned tokenizer (recon, DINO-aligned, and \cat{} alike), we fit a fixed channel-wise ZCA whitening transform on a few hundred training frames:
\begin{equation}
z' = s\,\Sigma^{-1/2}(z - \mu),
\label{eq:zca}
\end{equation}
where $\mu \in \mathbb{R}^4$ and $\Sigma \in \mathbb{R}^{4\times 4}$ are the channel mean and covariance pooled across spatial positions and frames, and $s$ is the global standard deviation of stock SD-VAE latents on the same environment. The affine map is inverted immediately before decoding, leaving single-frame reconstructions completely unchanged. As we demonstrate in \cref{app:norm}, channel ZCA whitening actually provides its largest gain to the \emph{reconstruction baseline} (roughly $+1.0$\,dB on robot arm and $+0.7$\,dB on pour water relative to scalar rescaling), because it amplifies low-variance channels where reconstruction VAEs bury temporal changes. All margins reported in \cref{sec:results} are therefore measured against this strictly stronger, whitened control.

\subsection{Identical Generative World Model}
\label{sec:wm}

For every tokenizer, we encode all trajectories offline, apply \cref{eq:zca}, and train the exact same 216M-parameter causal Diffusion Transformer $G_\theta$ (width 768, 10 layers, 12 heads) on windows of 16 or 17 consecutive latent frames. Actions are embedded and injected per frame through AdaLN, with causal temporal attention restricting each frame to attend only to itself and the past. Training uses flow matching \citep{lipman2023flow} with independent per-frame noise levels $\sigma_k \in [0, 1]$ following diffusion forcing \citep{chen2024diffusionforcing}:
\begin{equation}
\mathcal{L}_{\rm WM} = \mathbb{E}\Big\lVert G_\theta\big(\{(1-\sigma_k)z_k + \sigma_k\epsilon_k\}_k,\{\sigma_k\}_k, \bar a\big) - \{\epsilon_k - z_k\}_k \Big\rVert_2^2,
\label{eq:wm}
\end{equation}
with $\epsilon_k \sim \mathcal{N}(0, I)$. At inference, the first frame $z_0$ is held clean ($\sigma_0 = 0$) and all future latents are denoised jointly in 50 Euler steps under ground-truth actions, then decoded by the tokenizer's decoder $D$. Every world model trains for 60k steps in fp32 (with TF32) under identical hyperparameters (\cref{app:impl}).

% =============================================================================================
\section{Experimental Setup}
\label{sec:setup}

\paragraph{Environments.}
We evaluate across five simulated physical regimes from ACWM-Phys \citep{acwmphys2026} (\cref{tab:envs}): \textbf{pour water} (fluid), \textbf{cloth move} (deformable cloth draped over a sphere), \textbf{robot arm} (7-DoF articulated kinematics), \textbf{push rope} (deformable rope under planar pushing), and \textbf{push sand} (granular pile; frames resized from $240\times 400$ to $240\times 240$). We additionally analyze a sixth environment, \textbf{stack cube} (rigid Franka pick-and-place), where unconstrained prediction induces temporal latent collapse (\cref{sec:collapse}). Main comparisons use the in-distribution (IND) test split of each environment; out-of-distribution (OoD) splits (unseen water volume, cloth size, goal workspace, rope length, or sand particle count) are evaluated in \cref{app:ood}.

\begin{table}[t]
\centering\small
\caption{\textbf{ACWM-Phys environments.} Act.: action dimension and type ($\Delta$: per-step increments; abs.: absolute pusher pose). Res.: frame resolution ($^\dagger$resized from $240\times 400$). Len.: frames per episode. Train: training trajectories. Moving: fraction of IND test pixels changing by $>10/255$ within four frames.}
\label{tab:envs}
\begin{tabular}{llccccc}
\toprule
Environment & Physical Regime & Act. & Res. & Len. & Train & Moving \\
\midrule
pour water & fluid & 4, $\Delta$ & $128\times 128$ & 300 & 1000 & 14.0\% \\
cloth move & deformable & 8, $\Delta$ & $240\times 240$ & 65 & 2000 & 6.7\% \\
robot arm & articulated kinematics & 7, $\Delta$ & $240\times 240$ & 64 & 2002 & 2.1\% \\
push rope & deformable & 2, abs. & $240\times 240$ & 64 & 1500 & 1.1\% \\
push sand & granular & 7, abs. & $240\times 240^\dagger$ & 64 & 1784 & 3.2\% \\
\bottomrule
\end{tabular}
\end{table}

\paragraph{Metrics.}
Each world model rolls out open-loop from a conditioning frame sampled from the middle half of 50 held-out test trajectories under ground-truth actions. Alongside full-frame rollout \textbf{PSNR}, we report: (i)~\textbf{moving-part PSNR (Move)}, restricted to pixels whose ground truth changes by $>10/255$ within four frames so static backgrounds do not obscure dynamics errors; (ii)~a color-segmentation \textbf{pose error} measuring mask centroid distance normalized by image diagonal (Chamfer distance between masks for push rope; morphological opening removes the floor grid on robot arm); and (iii)~the \textbf{zero-action gap $\Delta_0$}, defined as the rollout PSNR lost when actions are zeroed at test time, quantifying action responsiveness.

\paragraph{Tokenizers and statistical protocol.}
We benchmark five tokenizers: \textbf{original} (stock SD-VAE), \textbf{recon} (15k-step reconstruction fine-tuning), \textbf{recon + dec.\ ref.} (budget-matched control), \textbf{recon + DINO align} (a VA-VAE-style baseline aligning latents to frozen DINOv2 patch features \citep{yao2025vavae} with identical decoder refinement and ZCA whitening; \cref{app:impl}), and \textbf{\cat{}}. Every configuration is trained across three random seeds ($\pm$ reports standard deviation across seeds). Because world-model seeds share data ordering and initialization noise, we additionally report \textbf{seed-paired differences} (\cat{} minus \textbf{recon + dec.\ ref.}) in \cref{tab:baselines} and \cref{fig:steps}. Main experiments train the models of each seed side by side on a single node (one GPU per world model); a complementary standalone multi-GPU data-parallel protocol in \cref{app:norm} confirms the same relative ordering within protocol.

% =============================================================================================
\section{Results}
\label{sec:results}

\begin{table}[t]
\centering\small
\caption{\textbf{Main benchmark across five ACWM-Phys environments} (IND test set, 3 seeds). Within each environment, every row uses the identical 216M causal DiT, training data, action alignment, and 60k-step budget; only the tokenizer differs. Move: moving-part PSNR (dB). Pose: segmented object centroid error ($\times 10^3$ of image diagonal; Chamfer distance on push rope). $\Delta_0$: PSNR drop when actions are zeroed. Best per environment and metric in bold.}
\label{tab:main}
\setlength{\tabcolsep}{7pt}
\begin{tabular}{llcccc}
\toprule
Environment & Tokenizer & PSNR $\uparrow$ & Move $\uparrow$ & Pose $\downarrow$ & $\Delta_0$ $\uparrow$ \\
\midrule
\multirow{5}{*}{pour water}
 & original SD-VAE & \ms{26.36}{.25} & \ms{18.64}{.30} & 11.8 & 5.17 \\
 & recon & \ms{28.79}{.15} & \ms{20.70}{.15} & 8.0 & 7.27 \\
 & recon + dec.\ ref.\ (control) & \ms{28.84}{.20} & \ms{20.74}{.18} & \textbf{7.6} & 7.33 \\
 & recon + DINO align & \ms{28.51}{.28} & \ms{20.39}{.29} & 7.7 & 7.02 \\
 & \cellcolor{catbg}\cat{} & \cellcolor{catbg}\ms{\textbf{28.91}}{.04} & \cellcolor{catbg}\ms{\textbf{20.81}}{.03} & \cellcolor{catbg}7.8 & \cellcolor{catbg}\textbf{7.40} \\
\midrule
\multirow{5}{*}{cloth move}
 & original SD-VAE & \ms{27.76}{.13} & \ms{16.57}{.12} & 8.6 & 6.10 \\
 & recon & \ms{28.20}{.09} & \ms{16.83}{.08} & 7.2 & 6.48 \\
 & recon + dec.\ ref.\ (control) & \ms{28.26}{.09} & \ms{16.90}{.08} & 7.3 & 6.55 \\
 & recon + DINO align & \ms{28.10}{.10} & \ms{16.75}{.10} & 7.7 & 6.38 \\
 & \cellcolor{catbg}\cat{} & \cellcolor{catbg}\ms{\textbf{28.61}}{.13} & \cellcolor{catbg}\ms{\textbf{17.21}}{.12} & \cellcolor{catbg}\textbf{7.0} & \cellcolor{catbg}\textbf{6.90} \\
\midrule
\multirow{5}{*}{robot arm}
 & original SD-VAE & \ms{32.77}{.09} & \ms{19.90}{.18} & 7.1 & 7.29 \\
 & recon & \ms{41.12}{.83} & \ms{25.64}{.98} & 4.0 & 14.86 \\
 & recon + dec.\ ref.\ (control) & \ms{41.00}{.51} & \ms{25.52}{.67} & 4.1 & 14.74 \\
 & recon + DINO align & \ms{39.42}{.33} & \ms{23.72}{.42} & 4.9 & 13.20 \\
 & \cellcolor{catbg}\cat{} & \cellcolor{catbg}\ms{\textbf{42.31}}{.38} & \cellcolor{catbg}\ms{\textbf{27.13}}{.48} & \cellcolor{catbg}\textbf{3.4} & \cellcolor{catbg}\textbf{16.10} \\
\midrule
\multirow{5}{*}{push rope}
 & original SD-VAE & \ms{34.46}{.06} & \ms{21.80}{.21} & 2.0 & 6.02 \\
 & recon & \ms{41.33}{.15} & \ms{23.12}{.05} & 1.9 & 11.89 \\
 & recon + dec.\ ref.\ (control) & \ms{41.48}{.09} & \ms{23.22}{.07} & 1.8 & 12.03 \\
 & recon + DINO align & \ms{41.59}{.21} & \ms{23.28}{.22} & \textbf{1.7} & 12.13 \\
 & \cellcolor{catbg}\cat{} & \cellcolor{catbg}\ms{\textbf{41.73}}{.04} & \cellcolor{catbg}\ms{\textbf{23.41}}{.01} & \cellcolor{catbg}1.8 & \cellcolor{catbg}\textbf{12.27} \\
\midrule
\multirow{5}{*}{push sand}
 & original SD-VAE & \ms{34.32}{.13} & \ms{21.74}{.20} & 2.3 & 12.06 \\
 & recon & \ms{37.23}{.16} & \ms{23.34}{.18} & 2.0 & 14.91 \\
 & recon + dec.\ ref.\ (control) & \ms{37.74}{.15} & \ms{23.92}{.17} & \textbf{1.9} & 15.47 \\
 & recon + DINO align & \ms{\textbf{37.79}}{.19} & \ms{\textbf{23.93}}{.16} & \textbf{1.9} & \textbf{15.54} \\
 & \cellcolor{catbg}\cat{} & \cellcolor{catbg}\ms{37.74}{.17} & \cellcolor{catbg}\ms{23.92}{.20} & \cellcolor{catbg}\textbf{1.9} & \cellcolor{catbg}15.52 \\
\bottomrule
\end{tabular}
\end{table}

\subsection{Domain Adaptation vs.\ Control-Aware Tokenization}
\label{sec:main}

\begin{figure}[t]
\centering
\includegraphics[width=\linewidth]{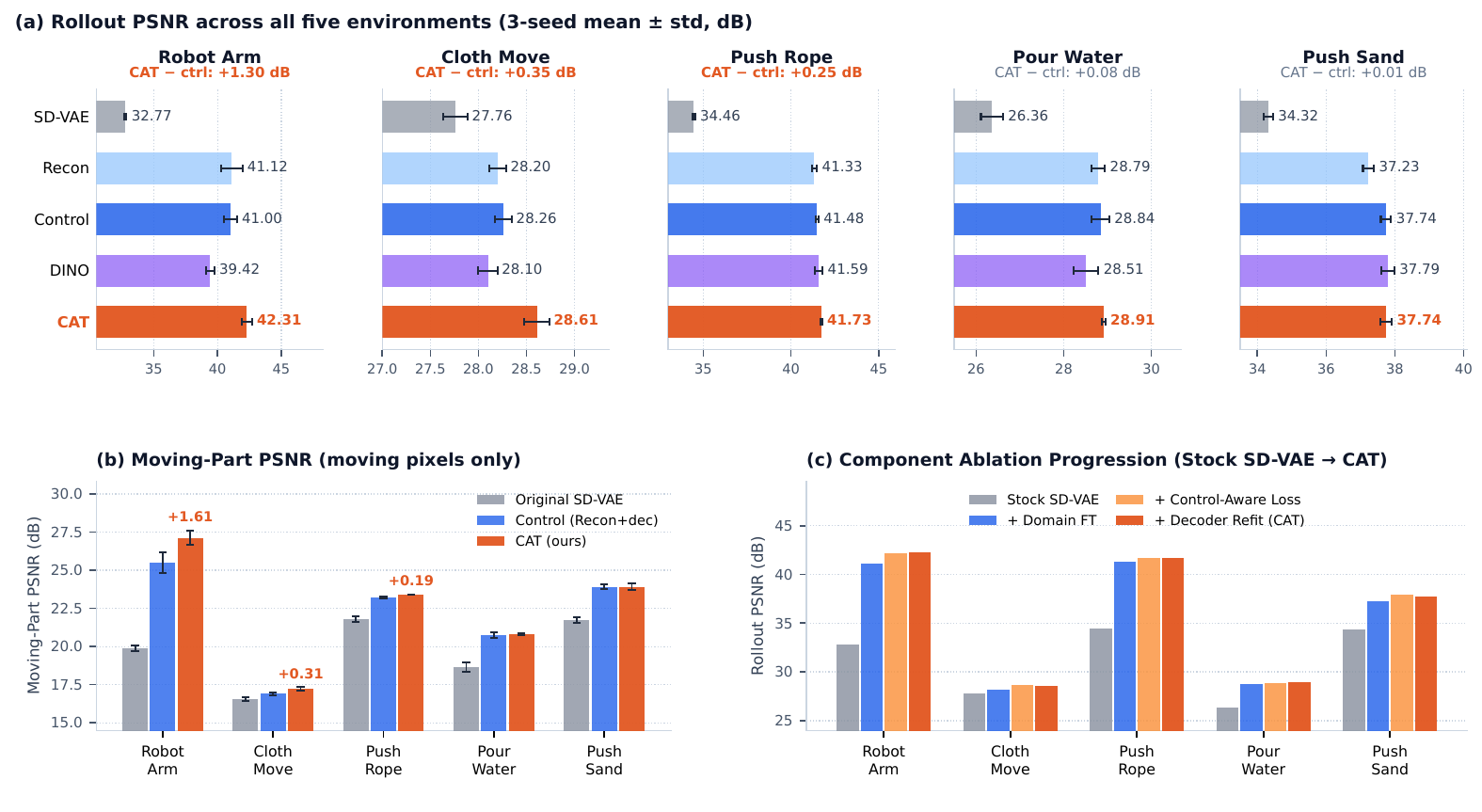}
\caption{\textbf{Visual summary of main rollout results and ablation progression across all five ACWM-Phys environments} (3-seed mean $\pm$ std, identical 216M causal DiT world model). (a)~Full-frame rollout PSNR comparing all five tokenizers; badges report the seed-paired gain of \cat{} over the budget-matched control (\textbf{recon + dec.\ ref.}). (b)~Moving-part PSNR restricted to moving pixels, highlighting the $+1.61$\,dB robot-arm, $+0.31$\,dB cloth-move, and $+0.19$\,dB push-rope improvements. (c)~Component-by-component progression showing how domain adaptation and control-aware supervision combine.}
\label{fig:main_bars}
\end{figure}

\begin{figure}[t]
\centering
\includegraphics[width=\linewidth]{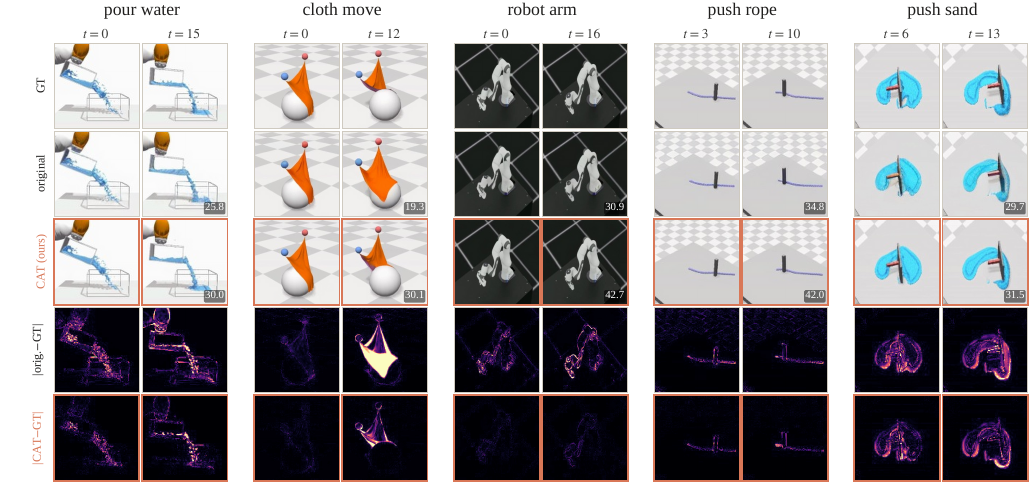}
\caption{\textbf{Qualitative open-loop rollouts} comparing stock SD-VAE and \cat{} under the identical world model, initial conditioning frame, and ground-truth actions. Bottom-right values give PSNR (dB) of the displayed late frame; bottom strips show absolute pixel error cropped around the moving object. Episodes are selected by largest margin of \cat{} over stock SD-VAE (for push rope and push sand, a high-margin episode with clear deformation). Much of the visual jump over stock SD-VAE reflects domain adaptation; \cref{fig:steps} isolates the additional margin over the budget-matched control.}
\label{fig:rollouts}
\end{figure}

\Cref{fig:main_bars} visualizes our main rollout benchmark, moving-part PSNR, and component ablation across all five physical regimes; \cref{tab:main} reports all four metrics, \cref{tab:ladder} decomposes the progression from stock SD-VAE to \cat{}, \cref{tab:baselines} isolates seed-paired gains over budget-matched controls, and \cref{fig:rollouts} illustrates qualitative pixel-space rollouts.

\begin{table}[t]
\centering\small
\caption{\textbf{Component-by-component ablation from pretrained SD-VAE to \cat{}} (IND rollout PSNR in dB, 3-seed mean; parentheses show delta from the row above). Each row is trained independently from the same SD-VAE initialization.}
\label{tab:ladder}
\newcommand{\dl}[1]{{\scriptsize(#1)}}
\begin{tabular}{lccccc}
\toprule
Tokenizer & pour water & cloth move & robot arm & push rope & push sand \\
\midrule
original SD-VAE & 26.36 & 27.76 & 32.77 & 34.46 & 34.32 \\
domain FT (recon) & 28.79\,\dl{$+$2.43} & 28.20\,\dl{$+$0.44} & 41.12\,\dl{$+$8.35} & 41.33\,\dl{$+$6.87} & 37.23\,\dl{$+$2.91} \\
+ control-aware loss & 28.89\,\dl{$+$0.09} & \textbf{28.66}\,\dl{$+$0.46} & 42.18\,\dl{$+$1.06} & 41.67\,\dl{$+$0.33} & \textbf{37.94}\,\dl{$+$0.71} \\
+ dec.\ ref.\ (\cat{}) & \textbf{28.91}\,\dl{$+$0.03} & 28.61\,\dl{$-$0.05} & \textbf{42.31}\,\dl{$+$0.12} & \textbf{41.73}\,\dl{$+$0.06} & 37.74\,\dl{$-$0.19} \\
\bottomrule
\end{tabular}
\end{table}

\begin{table}[t]
\centering\small
\caption{\textbf{Comparison against budget-matched baselines} (IND rollout PSNR in dB, 3 seeds). Every row receives identical decoder refinement and channel ZCA whitening. Bottom row reports seed-paired difference (\cat{} minus recon + dec.\ ref., mean $\pm$ std) and the fraction of seeds where \cat{} wins.}
\label{tab:baselines}
\begin{tabular}{lccccc}
\toprule
Tokenizer & pour water & cloth move & robot arm & push rope & push sand \\
\midrule
recon + dec.\ ref.\ (control) & 28.84 & 28.26 & 41.00 & 41.48 & 37.74 \\
recon + DINO align + dec.\ ref. & 28.51 & 28.10 & 39.42 & 41.59 & \textbf{37.79} \\
\rowcolor{catbg}\cat{} & \textbf{28.91} & \textbf{28.61} & \textbf{42.31} & \textbf{41.73} & 37.74 \\
\midrule
\cat{} $-$ control (seed-paired) & \ms{+0.08}{.18} & \ms{+0.35}{.21} & \ms{+1.30}{.45} & \ms{+0.25}{.13} & \ms{+0.01}{.24} \\
Seeds with \cat{} $>$ control & 2/3 & 3/3 & 3/3 & 3/3 & 2/3 \\
\bottomrule
\end{tabular}
\end{table}

\paragraph{Domain adaptation accounts for the largest jump over stock SD-VAE.}
Fine-tuning SD-VAE purely on target-domain frames yields massive rollout improvements across all five scenes: $+8.35$\,dB on robot arm, $+6.87$\,dB on push rope, $+2.91$\,dB on push sand, $+2.43$\,dB on pour water, and $+0.44$\,dB on cloth move (\cref{tab:ladder}). Because stock SD-VAE struggles to represent thin manipulators and synthetic domain textures, evaluating a new tokenizer solely against a frozen pretrained VAE can dramatically overstate the contribution of a dynamics loss.

\paragraph{Control-aware training adds consistent gains where actuators drive the scene.}
Over the strictly budget-matched control (\textbf{recon + dec.\ ref.}), \cat{} improves rollout PSNR by $+1.30$\,dB on robot arm ($+1.61$\,dB on moving pixels, reducing arm pose error from $4.1$ to $3.4$), $+0.35$\,dB on cloth move ($+0.31$\,dB on moving pixels, pose error $7.3 \to 7.0$), and $+0.25$\,dB on push rope ($+0.20$\,dB on moving pixels). Paired by seed, \cat{} outperforms the control on all $3/3$ seeds in each of these three environments (\cref{tab:baselines}), while also increasing the zero-action gap $\Delta_0$ alongside the accuracy gains. On pour water ($+0.08 \pm 0.18$\,dB) and push sand ($+0.01 \pm 0.24$\,dB), paired differences remain within seed variance.

\paragraph{Decoder refinement restores sharpness rather than driving dynamics gains.}
Refitting $D$ with $E$ frozen recovers most of \cat{}'s stage-1 reconstruction drop (\cref{fig:recroll}) while shifting rollout PSNR by at most $\pm 0.2$\,dB (\cref{tab:ladder}), confirming that the rollout advantage resides in the encoder's latent representation. On the reconstruction baseline, the same extra decoder training is largely neutral everywhere except on push sand, where it adds $+0.51$\,dB (from $37.23$ to $37.74$\,dB) and closes the gap to \cat{}, consistent with fine-grained granular particle texture benefiting disproportionately from extra pixel-decoding capacity.

\subsection{Why Prediction Diverges from Reconstruction}
\label{sec:dynamics}

\begin{figure}[t]
\centering
\begin{minipage}[t]{0.47\linewidth}
  \centering
  \includegraphics[width=\linewidth]{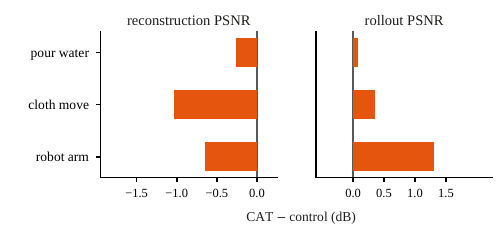}
  \caption{\textbf{Reconstruction vs.\ rollout PSNR} (\cat{} minus budget-matched control) on the three environments with measured reconstruction PSNR. \cat{} reconstructs worse in every case (left), yet predicts better or on par (right; mean seed-paired difference).}
  \label{fig:recroll}
\end{minipage}\hfill
\begin{minipage}[t]{0.49\linewidth}
  \centering
  \includegraphics[width=\linewidth]{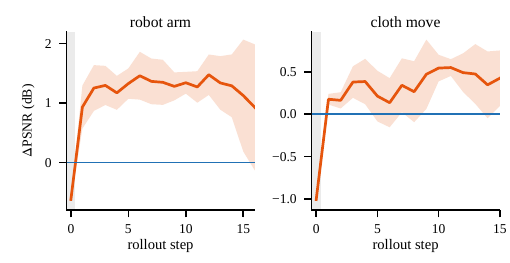}
  \caption{\textbf{Per-step rollout PSNR (\cat{} minus budget-matched control)}, seed-paired with $\pm 1$ std shaded. At step~0 (grey, re-encoding only), the control leads via sharper reconstruction; \cat{} overtakes immediately at step~1 and maintains its lead.}
  \label{fig:steps}
\end{minipage}
\end{figure}

If \cat{} were merely a higher-capacity autoencoder, it would reconstruct held-out frames better than the control. Instead, \cref{fig:recroll} shows the opposite: across all three environments with measured static reconstruction PSNR (pour water, cloth move, robot arm), \cat{} reconstructs \emph{worse} than \textbf{recon + dec.\ ref.}, yet achieves better or matched rollouts.

Per-step rollout curves make this separation unmistakable (\cref{fig:steps}). At step~0, the model simply passes the clean conditioning frame through $(E, D)$ without predicting, and \cat{} sits below zero on every environment ($-0.62$\,dB on robot arm, $-1.01$\,dB on cloth move, $-0.90$\,dB on push rope). On the very first predicted frame (step~1), \cat{} vaults above the zero line ($+0.93$\,dB on robot arm, $+0.18$\,dB on cloth move, $+0.52$\,dB on push rope) and sustains its advantage over the entire 16-step horizon.

\begin{figure}[t]
\centering
\includegraphics[width=\linewidth]{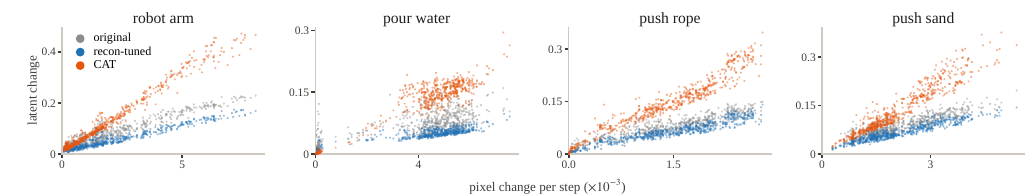}
\caption{\textbf{Latent displacement tracks visual motion.} Each dot is one step of a test episode, plotting normalized latent change $\lVert z_{t+1}-z_t\rVert$ against mean absolute pixel change. Pearson $r$ (original / recon / \cat{}): robot arm $0.95 / 0.96 / 0.99$, pour water $0.78 / 0.93 / 0.95$, push rope $0.92 / 0.95 / 0.97$, push sand $0.89 / 0.93 / 0.95$ (cloth move, omitted from panels for space: $0.91 / 0.92 / 0.95$). Stage-1 encoders retrained with the identical recipe (seed 0, 12 test episodes).}
\label{fig:latspeed}
\end{figure}

Two geometric measurements on stage-1 encoders explain why the denoiser finds \cat{} latents easier to forecast:

\paragraph{Latent speed mirrors visual motion.}
\Cref{fig:latspeed} plots normalized frame-to-frame latent displacement $\lVert z_{t+1}-z_t\rVert / \mathbb{E}\lVert z\rVert$ against mean absolute pixel change across 12 held-out test episodes. \cat{} increases the Pearson correlation in all five environments, reaching $r = 0.99$ on robot arm and eliminating spurious latent drift when the scene is stationary. Although even a downsampled pixel grid exhibits high speed correlation (so speed correspondence reflects cleaner temporal grounding rather than physical reasoning alone), stock and reconstruction-tuned VAEs frequently inject background jitter that violates even that simple property.

\begin{figure}[t]
\centering
\includegraphics[width=\linewidth]{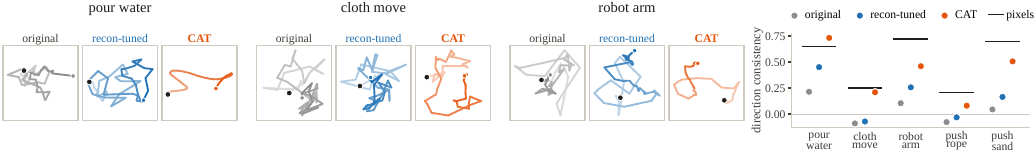}
\caption{\textbf{\cat{} produces smoother latent trajectories.} Left: single test episodes showing $z_t - z_0$ under a shared random 2-D projection preserving full-space step statistics (PCA hides high-frequency jitter outside the top components); black dot marks $t{=}0$, shading darkens over time. Right: mean cosine similarity between consecutive latent steps $z_{t+1}-z_t$ in the full latent space ($1$: straight continuation, $0$: random turns); black bars show $30\times 30$ downsampled pixel frames. Same encoders and episodes as \cref{fig:latspeed}.}
\label{fig:smooth}
\end{figure}

\paragraph{Smoother latent trajectories.}
In stock SD-VAE and recon, consecutive latent displacements $z_{t+1}-z_t$ point in nearly orthogonal or reversing directions (mean consecutive cosine $\le 0.26$ on robot arm and negative on cloth move and push rope), causing trajectories to zig-zag even during smooth physical motion (\cref{fig:smooth}). \cat{} aligns successive latent steps across every environment, increasing step cosine by $4.4\times$ on robot arm ($0.105 \to 0.460$), lifting cloth move from $-0.088$ to $+0.210$, and pushing pour water to $0.732$, bringing latent paths close to the smoothness of downsampled video.

\subsection{Dynamics Alignment vs.\ Semantic Alignment}
\label{sec:dino}

Aligning VAE latents with a strong pretrained vision backbone such as DINOv2 improves unconditional image diffusion \citep{yao2025vavae}. Does semantic alignment similarly help action-conditioned world models? Under an identical training budget, decoder refinement, and ZCA whitening (\cref{app:impl}), \textbf{recon + DINO align} trails the budget-matched reconstruction control on pour water ($28.51$ vs.\ $28.84$\,dB), cloth move ($28.10$ vs.\ $28.26$\,dB), and robot arm ($39.42$ vs.\ $41.00$\,dB, nearly $3$\,dB behind \cat{}), while tying within seed noise on push rope and push sand (\cref{tab:baselines}).

\begin{figure}[t]
\centering
\includegraphics[width=\linewidth]{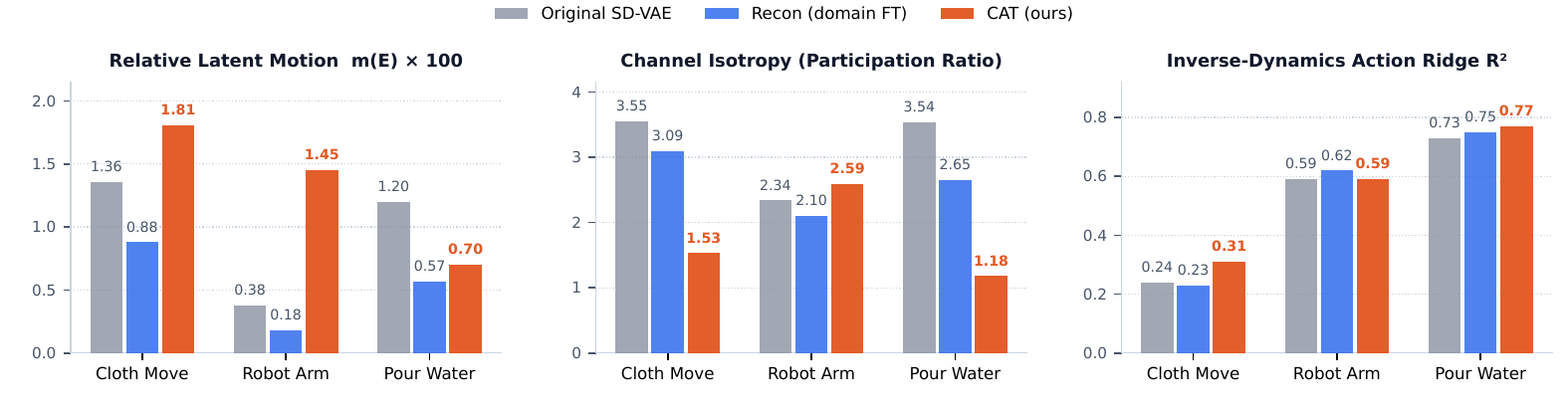}
\caption{\textbf{Encoder geometry probes prior to channel ZCA normalization} across cloth move, robot arm, and pour water (matching \cref{tab:probe}). Left: pure reconstruction fine-tuning reduces relative latent motion $m(E)$ in every environment, whereas \cat{} raises $m(E)$ sharply on cloth move and robot arm. Center: predictive supervision concentrates variance onto fewer channels (lower participation ratio), which stage-3 ZCA whitening restores. Right: inverse-dynamics linear action predictability ($R^2$).}
\label{fig:probes}
\end{figure}

Examining the relative latent motion $m(E)$ defined in \cref{eq:motion} reveals why (\cref{fig:probes}): DINOv2 alignment lowers $m(E)$ below that of \textbf{recon} in every environment, roughly halving it on average, whereas \cat{} raises $m(E)$ sharply above recon on robot arm ($0.18 \to 1.45$, $\times 100$) and cloth move ($0.88 \to 1.81$; \cref{app:probe}). With only four latent channels available per spatial cell, single-frame semantic alignment spends channel capacity on static visual semantics, whereas transition supervision preserves what actually moves under control.

\subsection{Diagnosing Failure: Temporal Motion Collapse on Rigid Scenes}
\label{sec:collapse}

Predictive fine-tuning without a stop-gradient is not unconditionally safe. Because $\mathcal{L}_{\rm pred} = \lVert P_\phi(z_t, \bar a_t) - z_{t+1}\rVert_2^2$ backpropagates into $z_{t+1}$, the encoder can exploit a degenerate shortcut: shrinking frame-to-frame differences so $z_{t+1} \approx z_t$. Neither SIGReg nor $\mathcal{L}_{\rm rec}$ blocks this shortcut: SIGReg constrains the \emph{marginal} distribution of $z$ across frames rather than temporal displacement, and an autoencoder can still reconstruct every static frame cleanly while packing temporal differences into tiny-variance channel directions.

To detect this behavior cheaply before committing compute to world-model training, we monitor the scale-free \textbf{relative latent motion}:
\begin{equation}
m(E) = \frac{\mathbb{E}\,\lVert E(o_{t+1}) - E(o_t)\rVert^2}{2\,\mathrm{Var}\,E(o)}.
\label{eq:motion}
\end{equation}
On pour water, cloth move, and robot arm, \cat{} raises $m(E)$ above the reconstruction baseline (\cref{tab:probe}). On a sixth ACWM-Phys environment, \textbf{stack cube} (rigid Franka pick-and-place), unconstrained predictive training instead cuts $m(E)$ several-fold and drops speed correlation from $0.95$ to $0.78$, leaving downstream rollout PSNR statistically indistinguishable from the control ($-0.04 \pm 0.31$\,dB over 5 seeds). Because per-frame reconstruction remains sharp and the stage-1 predictor achieves deceptively small MSE on the shrunken differences, collapse is easy to overlook unless $m(E)$ is checked explicitly. Fortunately, the encoder does not erase motion completely; it compresses temporal variation into low-variance channel directions that our channel ZCA whitening map (\cref{eq:zca}) largely restores. Adding an explicit motion-floor penalty $\max(0,\, 1 - m(E)/(\rho\, m(E_0)))^2$ relative to the initial encoder $E_0$ also prevents collapse during adaptation. We recommend logging $m(E)$ after stage~1 as a standard diagnostic for any predictive tokenizer.

% =============================================================================================
\section{Discussion and Limitations}
\label{sec:discussion}

\paragraph{When does dynamics-aware tokenization help?}
Across our five main environments, \cat{} delivers its clearest gain on robot arm ($+1.30$\,dB) and consistent seed-paired gains on cloth move ($+0.35$\,dB) and push rope ($+0.25$\,dB), all scenes where the controlled actuator directly drives the bulk of the visible pixel change (articulated links, grasped cloth corners, or a swept rope). On pour water and push sand, where the action triggers extended passive fluid flow or granular spreading that evolves largely under gravity and particle-particle collisions, \cat{} matches the domain-adapted control without surpassing it. Moving-pixel fraction alone cannot explain this split (robot arm moves $2.1\%$ of pixels and push sand moves $3.2\%$, \cref{tab:envs}), so we view direct-control versus passive-dynamics dominance as a falsifiable working hypothesis for future studies.

\paragraph{Limitations and open questions.}
Four boundaries qualify our conclusions:
\begin{enumerate}
\item \emph{In-distribution scope.} On the ACWM-Phys out-of-distribution splits (\cref{app:ood}), all adapted tokenizers lose most of their advantage over stock SD-VAE and their relative ranking varies by environment; our gains are established in-distribution, and improving OoD tokenizer generalization remains open.
\item \emph{Action conditioning vs.\ unconditional temporal prediction.} We did not ablate an action-blind (unconditional) latent predictor against $P_\phi(z_t, \bar a_t)$, so our experiments do not separate how much of \cat{}'s benefit comes from general temporal smoothness versus action conditioning specifically.
\item \emph{Architecture and scale.} We intentionally isolate one per-frame 4-channel image VAE (SD-VAE) and one 216M-parameter causal DiT backbone to run a clean, multi-seed controlled study. Extending \cat{} to temporally compressed video VAEs, discrete codebooks, or real-world robotics datasets is natural follow-up work.
\item \emph{Evaluation metrics.} Our pose metrics rely on color-mask centroids and Chamfer distances, which capture coarse object placement rather than cloth fold topology, contact correctness, or closed-loop planning performance.
\end{enumerate}

% =============================================================================================
\section{Conclusion}
\label{sec:conclusion}

Pixel reconstruction fidelity is an unreliable proxy for how well a tokenizer supports generative video world modeling. Under a confound-free protocol holding the 216M-parameter causal DiT, training data, latent scale, and decoder budget fixed, two practical lessons emerge. First, domain adaptation alone yields large gains over a frozen generic VAE and should serve as the standard baseline for tokenizer research. Second, adapting the tokenizer with action-conditioned latent prediction and frozen-encoder decoder refinement (\cat{}) produces smoother, motion-aligned latents and outperforms the stronger budget-matched control wherever actuator-driven motion dominates, even while reconstructing static frames less accurately. Tokenizers for world models should therefore be adapted directly for temporal predictability, monitored for motion collapse via $m(E)$, and evaluated against domain-adapted, channel-normalized controls.

\paragraph{Broader Impact Statement.}
This work studies representation learning for video world models in simulated physics benchmarks (ACWM-Phys) and does not train on personal or human-subject data. Improved action-conditioned world models can accelerate robotics simulation and safe offline policy evaluation, though generative video models generally warrant standard provenance practices if deployed on photorealistic real-world imagery.

\paragraph{Reproducibility and LLM Usage.}
All hyperparameters, action standardizations, and metric definitions are documented in \cref{app:impl}; interactive rollout comparisons, code, and checkpoints are available at \url{https://xavihart.github.io/CAT} and \url{https://github.com/xavihart/CAT}. Large language models assisted with prose editing and portions of the experiment scripts; the authors verified all text, code, and reported numbers.

% =============================================================================================
\bibliographystyle{tmlr}
\bibliography{refs}

% =============================================================================================
\appendix
\section{Experimental Settings and Metric Details}
\label{app:impl}

\begin{table}[ht]
\centering\small
\caption{\textbf{Training and evaluation hyperparameters.} Every tokenizer starts from SD-VAE (ft-mse); every world model shares the exact same architecture, data, and compute budget.}
\label{tab:settings}
\resizebox{\linewidth}{!}{%
\begin{tabular}{@{}ll@{\qquad}ll@{}}
\toprule
\multicolumn{2}{@{}l}{\textit{Tokenizer adaptation (recon and \cat{})}} & \multicolumn{2}{@{}l}{\textit{World model ($G_\theta$)}} \\
\midrule
Steps / batch & 15k / 24 frame pairs & Architecture & causal DiT, $d{=}768$, 10 layers, 12 heads (216M) \\
Optimizer & AdamW, lr $10^{-5}$ (VAE), $10^{-4}$ ($P_\phi$) & Objective & flow matching, per-frame noise levels \\
Loss weights & $w_p{=}1$, $\lambda_{\rm SIGReg}{=}0.1$ & Window & 16 or 17 latent frames, frame 0 clean \\
Predictor $P_\phi$ & 6-layer transformer, width 384, AdaLN & Actions & one per latent frame via AdaLN, standardized \\
Checkpoint & best validation reconstruction PSNR & Steps / batch / lr & 60k / 48 / $10^{-4}$ constant, no warmup/EMA \\
\midrule
\multicolumn{2}{@{}l}{\textit{Decoder refinement (control and \cat{})}} & Precision / clip & fp32 with TF32 / grad clip 1.0 \\
\midrule
Trainable & decoder + post-quant conv ($E$ frozen) & Hardware & one GPU per world model \\
Steps / loss & 12k / L1 + LPIPS on single frames & \multicolumn{2}{@{}l}{\textit{Evaluation}} \\
Optimizer & AdamW, lr $10^{-5}$, $\beta{=}(0.9,0.99)$, wd $10^{-4}$ & Test split & 50 IND test trajectories per environment \\
\midrule
\multicolumn{2}{@{}l}{\textit{Latent normalization}} & Window / sampling & 1 window (middle half, fixed seed) / 50 steps \\
Map & $z' = s\,\Sigma^{-1/2}(z-\mu)$ (train frames) & Seeds & 3 per tokenizer and environment \\
\bottomrule
\end{tabular}}
\end{table}

\Cref{tab:settings} lists all shared hyperparameters. Active action coordinates are standardized using training-set mean and standard deviation because raw action magnitudes differ widely across dimensions (three orders of magnitude on cloth move, two zero channels on pour water, and over an order of magnitude across robot-arm joints).

\paragraph{Metrics.}
Moving-part PSNR evaluates pixels whose ground-truth RGB intensity changes by more than $10/255$ within four frames. Pose error segments the active physical object in both ground truth and prediction via color thresholding and measures Euclidean centroid distance normalized by image diagonal (water on pour water, cloth on cloth move, sand pile on push sand, and manipulator on robot arm after morphological opening to suppress the floor grid); on push rope we measure Chamfer distance between binary rope masks. The zero-action gap $\Delta_0$ measures rollout PSNR lost when all actions are replaced by zeros at test time.

\paragraph{DINOv2 alignment baseline.}
A $1\times 1$ linear projector maps the $2\times 2$-packed VAE latent grid onto frozen DINOv2 patch embeddings, trained with VA-VAE's margin cosine and pairwise similarity losses \citep{yao2025vavae}. Between alignment weights $0.1$ and $0.5$, the lighter weight $0.1$ performed better in every environment and is the version reported. This baseline receives identical decoder refinement and ZCA normalization.

\section{Out-of-Distribution Evaluation}
\label{app:ood}

\begin{table}[h]
\centering\small
\caption{\textbf{Out-of-distribution rollout PSNR} (ACWM-Phys OoD test splits; identical world models and 3 seeds as \cref{tab:main}). Best per environment in bold.}
\label{tab:ood}
\begin{tabular}{lccccc}
\toprule
Environment & original SD-VAE & recon & recon + dec.\ ref. & DINO align & \cat{} \\
\midrule
pour water & \ms{25.43}{.26} & \ms{27.38}{.06} & \ms{27.40}{.10} & \ms{27.08}{.30} & \ms{\textbf{27.63}}{.12} \\
cloth move & \ms{26.95}{.15} & \ms{27.25}{.15} & \ms{\textbf{27.37}}{.33} & \ms{27.08}{.09} & \ms{26.96}{.17} \\
robot arm  & \ms{23.31}{.21} & \ms{23.29}{.36} & \ms{23.35}{.15} & \ms{\textbf{23.76}}{.12} & \ms{23.69}{.19} \\
push rope  & \ms{33.60}{.05} & \ms{38.76}{.03} & \ms{38.87}{.11} & \ms{38.86}{.12} & \ms{\textbf{39.00}}{.06} \\
push sand  & \ms{26.49}{.19} & \ms{27.28}{.07} & \ms{27.27}{.16} & \ms{26.46}{.18} & \ms{\textbf{27.81}}{.60} \\
\bottomrule
\end{tabular}
\end{table}

\Cref{tab:ood} evaluates the same trained world models on the OoD test splits of ACWM-Phys (unseen water volumes, cloth sizes, goal workspaces, rope lengths, or particle counts). Every model degrades sharply under distribution shift, most dramatically on robot arm, where all adapted tokenizers drop back near stock SD-VAE. Although \cat{} achieves the highest mean on pour water, push rope, and push sand (the latter with large seed variance), it trails the budget-matched control on cloth move and DINO alignment slightly leads on robot arm.

\section{Scalar vs.\ Channel ZCA Normalization}
\label{app:norm}

\begin{table}[ht]
\centering\small
\caption{\textbf{Scalar rescaling vs.\ channel ZCA whitening} (without decoder refinement). Pour water uses the main packed protocol; cloth move and robot arm use a standalone single-run protocol (4-GPU data parallelism). Superscript ${\rm s}$ denotes global scalar standard-deviation rescaling instead of \cref{eq:zca}. Best per environment and column in bold.}
\label{tab:full}
\begin{tabular}{llcccc}
\toprule
Environment & Tokenizer & $n$ & PSNR $\uparrow$ & Pose $\downarrow$ & $\Delta_0$ $\uparrow$ \\
\midrule
\multirow{5}{*}{pour water}
 & original SD-VAE & 3 & \ms{26.36}{.24} & 11.8 & 5.17 \\
 & recon$^{\rm s}$ & 2 & \ms{28.07}{.16} & 8.1 & 6.56 \\
 & recon & 3 & \ms{28.76}{.24} & 7.7 & 7.25 \\
 & \cat{}$^{\rm s}$ w/o dec & 3 & \ms{\textbf{28.89}}{.14} & \textbf{7.1} & \textbf{7.31} \\
 & \cat{} w/o dec & 3 & \ms{28.74}{.18} & 7.8 & 7.22 \\
\midrule
\multirow{5}{*}{cloth move}
 & original SD-VAE & 3 & \ms{27.70}{.11} & 8.2 & 6.03 \\
 & recon$^{\rm s}$ & 3 & \ms{27.83}{.24} & 7.2 & 6.07 \\
 & recon & 1 & 28.15 & 7.3 & 6.35 \\
 & \cat{}$^{\rm s}$ w/o dec & 3 & \ms{28.32}{.12} & 6.9 & 6.57 \\
 & \cat{} w/o dec & 3 & \ms{\textbf{28.68}}{.09} & \textbf{6.4} & \textbf{6.91} \\
\midrule
\multirow{5}{*}{robot arm}
 & original SD-VAE & 2 & \ms{32.43}{.01} & n/a & 6.97 \\
 & recon$^{\rm s}$ & 2 & \ms{38.11}{.08} & n/a & 11.92 \\
 & recon & 2 & \ms{39.15}{.01} & n/a & 12.89 \\
 & \cat{}$^{\rm s}$ w/o dec & 2 & \ms{\textbf{39.33}}{.66} & n/a & \textbf{13.15} \\
 & \cat{} w/o dec & 3 & \ms{38.71}{1.30} & n/a & 12.48 \\
\bottomrule
\end{tabular}
\end{table}

\Cref{tab:full} compares channel ZCA whitening (\cref{eq:zca}) against simple scalar rescaling. Channel whitening consistently boosts the reconstruction baseline ($+0.69$\,dB on pour water, $+0.32$\,dB on cloth move, $+1.04$\,dB on robot arm) by amplifying low-variance channels where reconstruction-trained encoders compress temporal motion. Consequently, while unrefined \cat{} clearly outperforms scalar-rescaled recon across all three environments, channel whitening tightens the baseline and also rescues motion-collapsed encoders (\cref{sec:collapse}). With decoder refinement included, \cat{} maintains a clear lead on robot arm and cloth move (\cref{tab:main}).

\section{Encoder Geometry Probes and SIGReg Sensitivity}
\label{app:probe}
\label{app:ablations}

\begin{table}[h]
\centering\small
\caption{\textbf{Left: Encoder latent probes} (raw outputs prior to ZCA normalization on test frames). PR: participation ratio of the $4\times 4$ channel covariance ($4$ = isotropic). top-10\%: share of $|\Delta z|$ in the 10\% most-changing spatial cells. motion: $m(E)\times 100$ (\cref{eq:motion}). inv-$R^2$: ridge regression predicting $a_t$ from $(z_t, \Delta z_t)$. $r$: scale factor $\sigma_{\rm orig}/\sigma$. \textbf{Right: SIGReg weight sweep on pour water} (scalar rescaling, no decoder refinement, seed 0).}
\label{tab:probe}
\label{tab:abl}
\begin{tabular}{llccccc}
\toprule
Env & Tokenizer & PR & top-10\% & motion & inv-$R^2$ & $r$ \\
\midrule
\multirow{3}{*}{pour water}
 & original & 3.54 & .83 & 1.20 & .73 & 1.0 \\
 & recon & 2.65 & .77 & 0.57 & .75 & $\approx 1$ \\
 & \cat{} & 1.18 & .91 & 0.70 & \textbf{.77} & 1.6 \\
\midrule
\multirow{3}{*}{cloth move}
 & original & 3.55 & .97 & 1.36 & .24 & 1.0 \\
 & recon & 3.09 & .97 & 0.88 & .23 & $\approx 1$ \\
 & \cat{} & 1.53 & .97 & 1.81 & \textbf{.31} & 5.6 \\
\midrule
\multirow{3}{*}{robot arm}
 & original & 2.34 & .94 & 0.38 & .59 & 1.0 \\
 & recon & 2.10 & .93 & 0.18 & \textbf{.62} & $\approx 1$ \\
 & \cat{} & 2.59 & .94 & 1.45 & .59 & 10.2 \\
\bottomrule
\end{tabular}\hfill
\begin{tabular}{lc}
\toprule
SIGReg $\lambda$ & PSNR (dB) \\
\midrule
$\lambda = 0.03$ & \textbf{29.01} \\
$\lambda = 0.10$ (default) & 28.81 \\
$\lambda = 0.30$ & 28.80 \\
$\lambda = 1.00$ & 28.91 \\
\bottomrule
\end{tabular}
\end{table}

Pure reconstruction fine-tuning reduces relative latent motion $m(E)$ in every environment as static textures become cheaper to encode tightly; ZCA whitening partially reverses this compression (\cref{app:norm}). Predictive training shrinks raw latent scale (by up to $10.2\times$ on robot arm) and concentrates variance onto fewer channels (lowering PR), both removed by \cref{eq:zca} prior to world-model training. Downstream rollout PSNR is insensitive to the SIGReg weight $\lambda$ across more than an order of magnitude (\cref{tab:abl}); we fix $\lambda = 0.1$ throughout.

\end{document}